\documentclass[letterpaper, 10 pt, conference]{ieeeconf}

\IEEEoverridecommandlockouts

\usepackage{amsmath}
\usepackage{amssymb}
\usepackage{graphicx}
\usepackage{stfloats} % fix placement of the results tables
\usepackage{booktabs}
\usepackage{multirow}
\usepackage{algorithm}
\makeatletter
\newcommand{\fs@marginruled}{%
  \fs@ruled
  \def\@fs@pre{\vskip4pt\hrule height.8pt depth0pt\kern2pt}}
\makeatother
\floatstyle{marginruled}
\restylefloat{algorithm}
\floatstyle{ruled}
\usepackage{algpseudocode}
\usepackage{siunitx}
\usepackage{tabularx}
\usepackage{makecell}

\usepackage{dsfont}

\usepackage{caption}
\usepackage{subcaption}
\DeclareCaptionStyle{marginruled}{labelfont=bf,labelsep=space,strut=0}
\usepackage[T1]{fontenc}
\usepackage[utf8]{inputenc}

\makeatletter
\let\NAT@parse\@undefined
\makeatother
\usepackage[hidelinks]{hyperref}
\title{\LARGE \bf
Predictive Auxiliary Objective for Payload-Adaptive Multi-Motion Humanoid Balancing
}

\author{Maciej Stępień$^{1, 2}$, Constant Roux$^{1}$ and Olivier Stasse$^{1, 2}$% <-this % stops a space
\thanks{$^{1}$LAAS-CNRS, Université de Toulouse, France\newline{\tt\small firstname.lastname@laas.fr}}%
\thanks{$^{2}$Artificial and Natural Intelligence Toulouse Institute, France}%
}

\begin{document}

\maketitle
\thispagestyle{empty}
\pagestyle{empty}

\begin{abstract}

Achieving versatile humanoid control requires a single policy that can execute many diverse motions while remaining robust to unobserved environment conditions, such as payloads carried in the robot's hands.
Each of these requirements is demanding on its own, and combining them compounds the difficulty: the same policy must represent motions with very different dynamics and, for each of them, infer conditions it never observes directly.
A common way to achieve such robustness in reinforcement learning is to condition the policy on a long history of observations, encoded by a history encoder trained end-to-end.
We show that this history encoder can be trained more effectively with an auxiliary future-observation prediction objective, derived from intention-conditioned flow occupancy models, which treats each motion-payload combination as a latent \textit{intention} to be inferred from history.
The prediction objective is optimized online from a replay buffer of recent trajectories, alongside standard PPO.
We evaluate on a challenging benchmark of dynamic whole-body balancing motions with unknown hand payloads on a full-size Unitree H1-2.
Our method improves normalized return over A-RMA and long-short-history baselines in simulation, and increases single-leg balancing time under load on hardware.
Videos and code are available at \url{https://macstepien.github.io/PAO/}

\end{abstract}

\section{Introduction}

One promising direction toward autonomy in humanoid robotics is to use deep reinforcement learning (RL) to train universal motion controllers~\cite{sonic, bfm0, lacoloco}.
This approach first acquires whole-body motion skills - walking, squatting, balancing - which can be composed by a high-level controller to solve downstream tasks such as whole-body loco-manipulation, for instance walking to a destination and squatting to pick up an object.
A single policy can support smooth transitions between behaviors and composition of learned skills~\cite{bfm0}.
Training such a policy is difficult because motions with very different dynamic characteristics must be learned at once.

Multi-motion controllers are typically trained to tolerate a moderate degree of variation in the robot and its environment, such as varying ground friction, using domain randomization together with a short observation history~\cite{omnixtreme, omnih2o}.
This is adequate when the variation is small, but the approach degrades when the perturbation is larger - a payload carried in the robot's hands is such a case.
Work on adaptation~\cite{arma, lsh_cnn} shows that a long observation history carries enough information to identify robot and terrain parameters online, but this has so far been demonstrated on bipedal locomotion.

Recent work in deep RL uses an occupancy measure over future observations to infer \textit{intentions} from a dataset of trajectories solving different tasks~\cite{infom}.
We propose to treat a motion \emph{together with the environment conditions under which it is executed} as a single task, e.g. perform one-leg balance with 4\,\text{kg} in the right hand, perform one-leg balance with 4\,\text{kg} in the left hand, perform squat with 4\,\text{kg} in both hands.
While~\cite{infom} infers intentions over behaviors, our formulation extends the notion to the environment conditions as well, so the same approach must identify not only which motion is being executed but also under which payload.
We adapt this idea to online policy training: the long-history encoder doubles as an intention encoder and is trained with an auxiliary objective that predicts future observations, while the policy network is trained with reward maximization.
This is an instance of the general strategy of learning an auxiliary task alongside the reward-defined one~\cite[Sec.~17.1]{suttonbarto}, and it gives the encoder a dense learning signal that the reward objective alone does not provide.

On a benchmark of three dynamic balancing motions with unknown hand payloads, our method improves normalized return over the strongest baseline in simulation, and increases single-leg balancing time under a 4\,\text{kg} payload on a full-size Unitree H1-2.

\begin{figure}[t]
    \centering
    \includegraphics[width=0.99\linewidth]{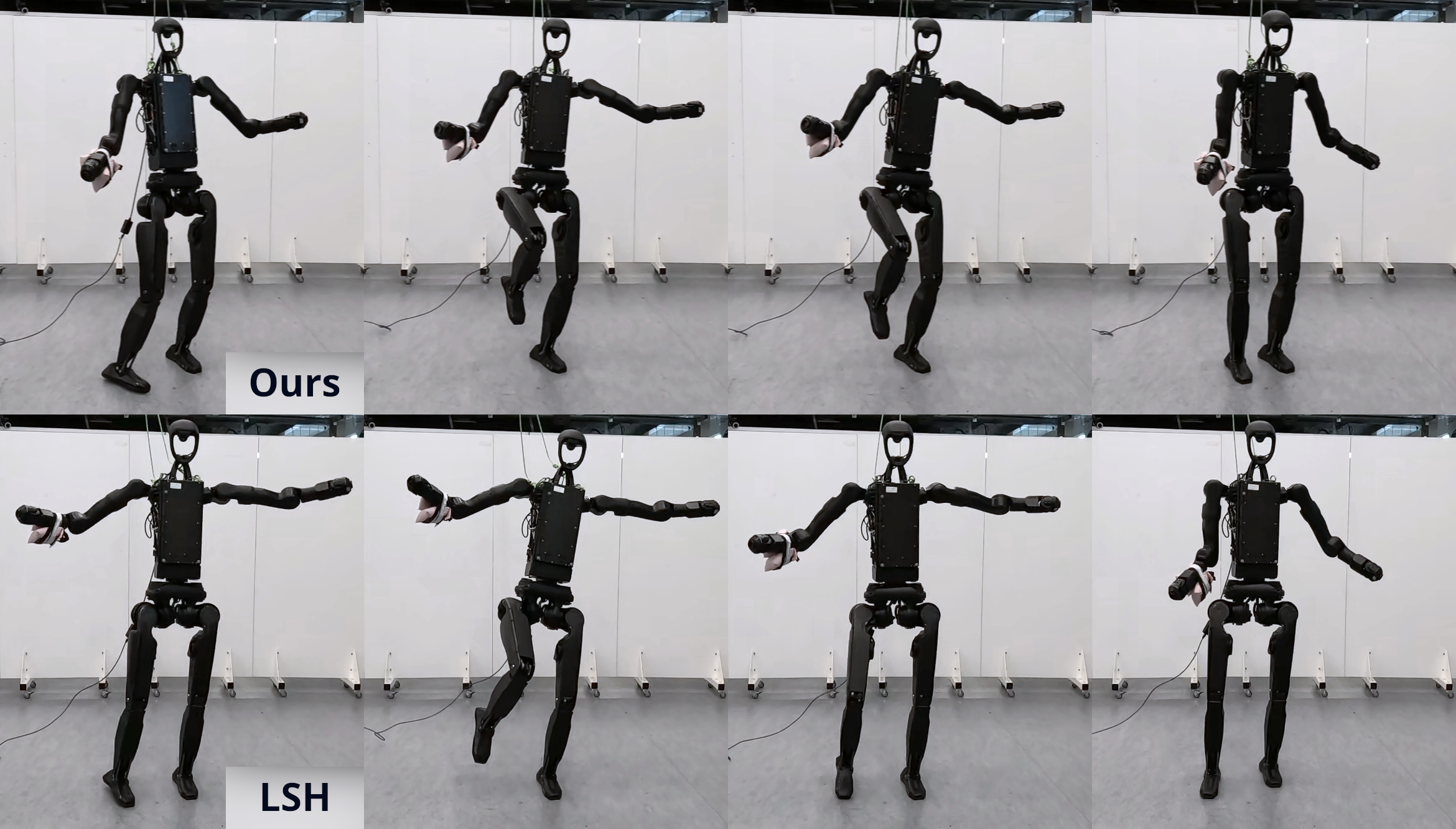}
    \caption{Balancing sequences with a 4\,\text{kg} payload. Our method (top) improves motion quality and balancing time over the LSH baseline (bottom).}
    \label{fig:real_robot}
\end{figure}

\subsection{Contributions}

\begin{enumerate}
    \item We introduce an algorithm that trains a long-history encoder with a \textbf{future observation prediction objective} based on~\cite{infom}, while training the policy network with the standard policy gradient.
    \item We apply it to the difficult problem of imitating dynamic, one-leg balancing motions on the full-size humanoid, using a \textbf{single policy shared across multiple motions} and introducing \textbf{payloads of unknown mass} on the robot's arms.
    \item We compare our method against A-RMA~\cite{arma} and long-and-short history~\cite{lsh_cnn} baselines both in simulation and on hardware with the full-sized humanoid Unitree H1-2, as shown in Fig.~\ref{fig:real_robot}, observing improved reference tracking across all motions in simulation and improved single-leg balancing under an unobserved payload on hardware.
\end{enumerate}

\section{Related work}

A popular approach encodes the observation history with a CNN to produce a compact latent that the policy can condition on.
RMA~\cite{rma} trains this in two phases.
First, a \textit{teacher} policy is trained with access to privileged information, such as the explicit payload mass.
Second, a history encoder is then trained to reproduce the teacher's privileged encoding from the observation history alone.
This is effective on quadrupeds, but bipeds are more challenging, and A-RMA~\cite{arma} shows that a third phase, which retrains the policy network using the history encoding, is necessary.

Li et al.~\cite{lsh_cnn} show that a CNN over a long history combined with a short history fed directly to the policy, with a simple single-phase training procedure, outperforms A-RMA across a range of bipedal locomotion tasks.
They further report that a convolutional encoder is in practice both more effective and easier to train than a recurrent one such as an LSTM.
This motivates our architectural choices.
In contrast to both~\cite{arma} and~\cite{lsh_cnn}, we use a full humanoid robot and consider difficult whole-body balancing motions.

Liu et al.~\cite{locoformer} demonstrate strong adaptation when scaling a transformer policy across many embodiments. We address a smaller-scale problem - a single humanoid embodiment - and focus on the training objective for the encoder rather than on model scale.

Adaptation is also studied in work on multi-motion controllers trained as behavioral foundation models~\cite{bfm0}, but there it is performed by optimizing over a learned motion representation using a robot model with known mass. Our setting differs: the relevant parameters are never observed and must be inferred from the observation history at run time.

\section{Preliminaries}

The policy $\pi$ is trained using RL in the discounted Partially Observable Markov Decision Process setting:
\begin{equation} \label{eq:mdp}
\begin{aligned}
    \max_{\pi} \quad \mathbb{E}_{p(\tau | \pi)}
    \left[ \sum_{t=0}^{T-1} \gamma^t r_t \right],
\end{aligned}
\end{equation}
where $\gamma$ is the discount factor, $T$ the time horizon, and $\tau=\{ o_0, a_0, r_0, o_1, ...., o_{T-1}, a_{T-1}, r_{T-1}, o_{T} \}$ a trajectory sampled from $\pi$. The observations $o$ are the subset of the full state $s \in S$ that is available to the robot, $a$ the actions, and $r$ the rewards.

Because a single observation does not determine the state, the policy acts on a history of past observations and actions rather than on $o_t$ alone.
History $h_t$ is defined as $\{ o_t, a_{t-1}, o_{t-1}, a_{t-2}, ..., o_{t-49}, a_{t-50}\}$, which enables the policy to adapt its behavior under partial observability.
The policy is represented by a deep neural network with parameters $\theta$ and trained with PPO~\cite{ppo} to optimize the objective in Eq.~\ref{eq:mdp}.
A value function $V$ with parameters $\omega$ is trained alongside the policy using a regression objective.
Together, the policy, value and entropy terms form the PPO loss $\mathcal{L}_{PPO}(\theta, \omega)$ from~\cite[Eq.~9]{ppo}.

\subsection{Intention encoding} \label{sec:intention_encoding}

Zheng et al.~\cite{infom} introduce a pre-training method for deep RL that operates on a dataset of trajectories generated by a set of behavioral policies $\beta$.
Different policies in the dataset solve different tasks - perform a squat, perform a one-leg balance - and the dataset is unlabeled: only the trajectories $\{o_0, a_0, o_1, a_1, ..., o_T, a_T \}$ are observed.

This dataset is used to approximate the \textit{occupancy measure} $p^{\rho}(o_f | o_t, a_t)$, the discounted distribution over future observations $o_f$ under a policy $\rho$.
The occupancy measure satisfies a Bellman equation:
\begin{multline} \label{eq:occ_measure}
p^{\rho}(o_f | o_t, a_t) = (1-\gamma)\delta_{o_t}(o_f) \\ + \gamma \mathbb{E}_{    \begin{subarray}{c}
o_{t+1} \sim p(o_t, a_t) \\
a_{t+1} \sim \rho(a_{t+1} | o_{t+1}) \\
\end{subarray}
}
[p^{\rho}(o_f | o_{t+1}, a_{t+1})],
\end{multline}

where $\delta_{o_t}$ is the Dirac delta measure centered at $o_t$.

The problem of obtaining the occupancy measure can be formulated as maximizing the expected log probability of a future observation given the starting observation and action, which is sampled from the dataset distribution of behavioral policies $p^\beta$:

\begin{equation} \label{eq:maxlogprob}
\max_{p^{\rho}} \quad \mathbb{E}_{p^\beta(o_t, a_t, o_f)}
    \left[ \log p^{\rho}(o_f | o_t, a_t) \right],
\end{equation}

where $o_f$ is a future observation from the same trajectory as ($o_t, a_t$).

A latent variable $z$ can be introduced to denote the intention - which of the different tasks represented in the dataset the robot is performing. As the dataset is unlabeled, $z$ is inferred from the trajectory by an intention encoder $\phi(z|o_{t+1}, a_{t+1})$.
The occupancy measure $p^{\rho}(o_f | o_t, a_t)$ is approximated by a distribution $ q_d(o_f | o_t, a_t, z)$.
Using an evidence lower bound, the objective can be changed to a lower bound on Eq.~\ref{eq:maxlogprob}:

\begin{multline} \label{eq:elbo}
\max_{\phi, q_d} \quad \mathbb{E}_{p^\beta(o_t, a_t, o_f, o_{t+1}, a_{t+1})}  \\
    \Bigl[ \mathbb{E}_{\phi(z | o_{t+1}, a_{t+1})} \left[ \log q_d(o_f| o_t, a_t,z) \right] \\ - \lambda D_{KL}( \phi(z|o_{t+1}, a_{t+1}) \,\|\, p(z)) \Bigr],
\end{multline}

where $p(z) = \mathcal{N}(0, I)$ is a Gaussian prior and $\lambda$ controls the strength of the KL regularization.
Inferring $z$ from the next transition follows from a consistency assumption - $(o_t, a_t)$ and $(o_{t+1}, a_{t+1})$ from the same trajectory share an intention - and is important to avoid overfitting~\cite{infom}.

Flow matching can be used instead of directly maximizing log probability to model the distribution of the occupancy measure~\cite{infom}, resulting in the future observations prediction objective:

\begin{multline} \label{eq:flow_objective}
\min_{\phi, \psi} \quad \mathcal{L}_{\text{flow}}(\phi, \psi) + \\ \lambda \mathbb{E}_{p^\beta(o_{t+1}, a_{t+1})}
    \left[ D_{KL}( \phi (z|o_{t+1}, a_{t+1}) \,\|\, p(z)) \right].
\end{multline}

$\mathcal{L}_{\text{flow}}$ is the SARSA temporal-difference flow-matching loss of~\cite{tdflows}.
The distribution $q_d$ is modeled by a time-dependent vector field $\psi$, parameterized by a neural network with parameters $\kappa$.
The intention encoder $\phi$ is parameterized by a neural network with parameters $\nu$.

\begin{equation}
\begin{split}
\mathcal{L}_{\text{flow}}(\phi, \psi) = (1-\gamma)\mathcal{L}_{\text{cur}}(\phi, \psi) + \gamma\mathcal{L}_{\text{fut}}(\phi, \psi) .
\end{split}
\end{equation}

This objective has an intuitive explanation: with probability $1-\gamma$ the episode ends, in which case the flow should point to the current observation $o_t$; with probability $\gamma$ it continues, in which case the current flow should match the flow at the next observation~\cite{infom}.
The loss for the current observation is defined as:

\begin{multline}
\mathcal{L}_{\text{cur}}(\phi, \psi) = \\
 \mathbb{E}_{\begin{subarray}{c}
(o_t, a_t,o_{t+1}, a_{t+1}) \sim p^{\beta} \\[2pt]
z \sim \phi(z \mid o_{t+1}, a_{t+1}) \\[2pt]
u \sim Unif([0, 1]), \epsilon \sim \mathcal{N}(0, I) \\
\end{subarray}} \Big[ \Big\Vert \psi(u, o^u_t, o_t, a_t, z) - (o_t - \epsilon) \Big\Vert^2_2 \Big],
\end{multline}
where $u$ is the flow time and $o^u_t = (1-u)\epsilon + uo_t$ is the noised observation.

The loss for the future observation is defined as:
\begin{multline}
\mathcal{L}_{\text{fut}}(\phi, \psi) = \\
\mathbb{E}_{    \begin{subarray}{c}
(o_t, a_t,o_{t+1}, a_{t+1}) \sim p^{\beta} \\[2pt]
z \sim \phi(z \mid o_{t+1}, a_{t+1}) \\[2pt]
u \sim Unif([0, 1]), \epsilon \sim \mathcal{N}(0, I) \\
\end{subarray}
} \Bigg[ \Bigg\Vert
\begin{aligned}
&\psi(u, \bar{o}^u_f, o_t, a_t, z) \\ &\quad - \bar{\psi}(u, \bar{o}^u_f, o_{t+1}, a_{t+1}, z)
\end{aligned}
\Bigg\Vert^2_2 \Bigg],
\end{multline}

 where $\bar{\cdot}$ denotes the stop-gradient operator, $\bar{o}^u_f = (1-u)\epsilon + u\bar{o}_f$ is the noised future observation, and $\bar{o}_f$ is the predicted future observation, obtained by integrating the current vector-field predictions with an Euler integration~\cite{infom}.

\section{Method}

\subsection{Architecture}

\begin{figure}[h]
\vspace{0.5em}
\centering
\includegraphics[width=0.45\textwidth]{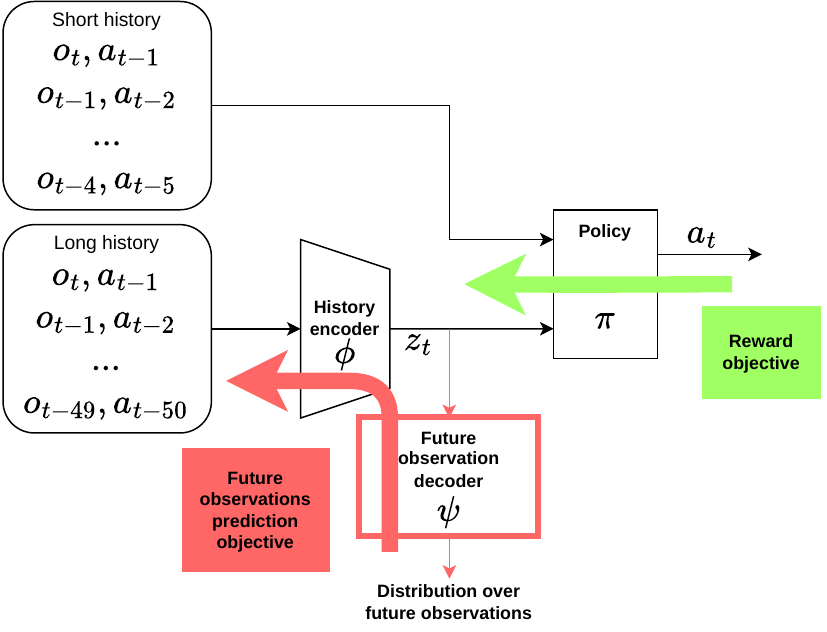}
\caption{Conceptual representation of our architecture for the actor. Large arrows represent the flow of gradients during backpropagation. Red color indicates the new parts introduced in our method in comparison to~\cite{lsh_cnn}.}
\label{fig:arch}
\end{figure}

We use the two-part architecture of~\cite{lsh_cnn}, shown in Fig.~\ref{fig:arch}: a \textbf{history encoder} extracts a latent $z$ from a long observation history, and a policy network produces actions taking into account this latent representation, a short history of observations, and the tracking goal.

\subsection{The auxiliary objective}

In contrast to~\cite{lsh_cnn}, in our approach the history encoder is trained with a \textbf{future observation prediction objective} based on~\cite{infom}.
The history encoder also doubles as an intention encoder of Section~\ref{sec:intention_encoding}.
Under this formulation the behavioral policies correspond to concrete task instances, e.g. perform one-leg balance with 4\,\text{kg} in the right hand, perform one-leg balance with 4\,\text{kg} in the left hand, or perform squat with 4\,\text{kg} in both hands.
These combinations of movement and environment condition are what the encoder must infer as intentions.

While~\cite{infom} operates on a fixed offline dataset, we train online: the dataset is a replay buffer of recent trajectories collected by the current policy.
The intention encoder's input is also modified.
Rather than the single next transition $(o_{t+1}, a_{t+1})$, we use the history, $h_{t+1}$.
Since every pair $(o_t, a_t)$ along a trajectory shares the same intention, extending the conditioning to a history does not violate the consistency assumption.
This formulation is used for the future observation prediction loss; during PPO optimization the history encoder receives $h_t$.
We call this modified, dual, intention-history encoder $\phi^H$.

\subsection{Actor and critic}

Separate history encoders are used for the actor and the critic, with the prediction objective applied only to the actor's; the critic's encoder is trained by the critic loss alone.
Consequently only one flow field $\psi$ network is used.
The motivation for these choices is discussed alongside the ablation results in Section~\ref{sec:lsh_ablation}.

Simplified pseudocode of our method is presented in Algorithm~\ref{alg:train}.

% Keep the algorithm and motion montage at separate column tops.
\setcounter{topnumber}{1}
\begin{algorithm}[h]
\caption{PPO training with a predictive auxiliary objective. $\mathcal{L}_{\text{KL}}$ is the KL term in Eq.~\ref{eq:flow_objective}. Hyperparameters are given in Table~\ref{tab:hyperparams}.}
\label{alg:train}
\begin{algorithmic}[1]
\State \textbf{Input:} policy $\pi_\theta$, value $V_\omega$, history-intention encoder
       $\phi^H_{\nu}$, flow field $\psi_{\kappa}$, replay buffer $\mathcal{D}$
       of capacity $C$
\State \textbf{Hyperparams:} $K$, $M$, $\gamma, \lambda$, $\alpha$
\State $\bar\kappa \gets \kappa$ \Comment{Initialize target flow field $\bar\psi$}
\State $c \gets 0$ \Comment{PPO update counter}
\For{each iteration}
    \State collect rollout with $\pi_\theta$, storing per-step
           $(o_t, a_t, \text{done}_t)$ into $\mathcal{D}$
    \State \textbf{update} $\theta,\omega$ with PPO loss $\mathcal{L}_{\text{PPO}}$
    \State $c \gets c + 1$
    \If{$c \bmod K = 0$}
        \For{$M$ steps}
            \State sample transitions
                   $\mathcal{B}=(h_{t+1}, a_{t+1})\sim\mathcal{D}$
            \State \textbf{update} $\nu,\kappa$ on
                   $\mathcal{L}_{\text{flow}} + \lambda\mathcal{L}_{\text{KL}}$ with $\mathcal{B}$
            \State $\bar{\kappa} \gets (1{-}\alpha)\bar{\kappa} + \alpha\kappa$
        \EndFor
    \EndIf
\EndFor
\end{algorithmic}
\end{algorithm}

\begin{figure}[t]
    \vspace{0.5em}
    \centering
    \begin{subfigure}[b]{0.325\linewidth}
        \includegraphics[width=\linewidth]{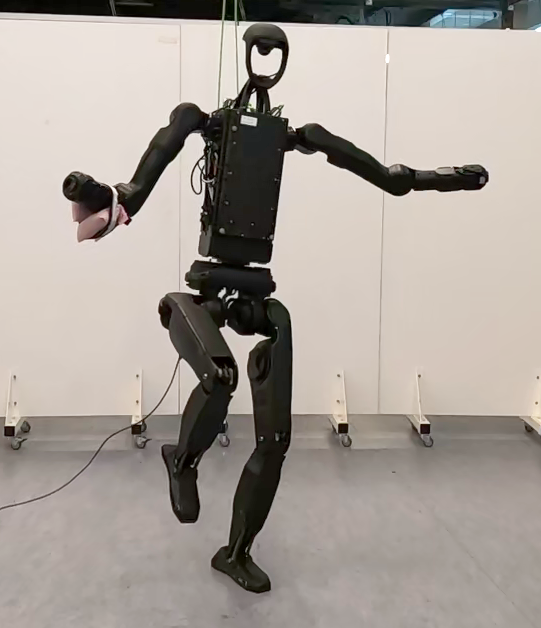}
        \caption{Kung fu}
    \end{subfigure}
    \hfill
    \begin{subfigure}[b]{0.325\linewidth}
        \includegraphics[width=\linewidth]{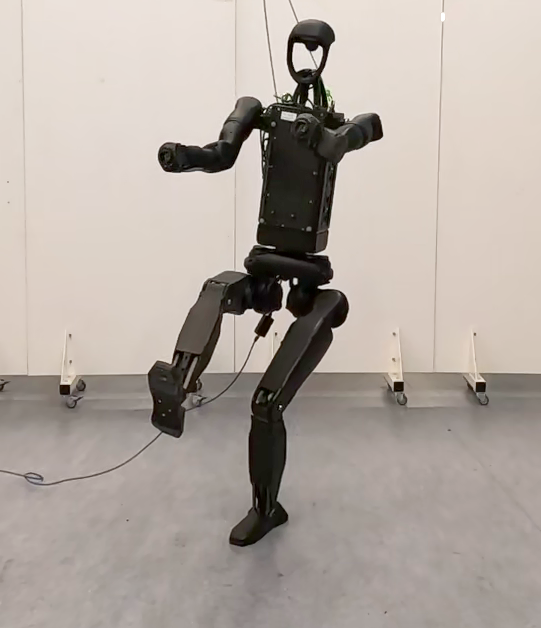}
        \caption{Pistol squat}
    \end{subfigure}
    \hfill
    \begin{subfigure}[b]{0.325\linewidth}
        \includegraphics[width=\linewidth]{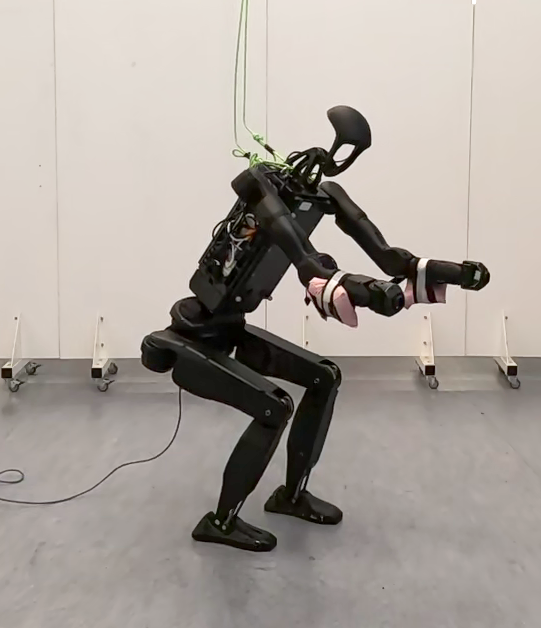}
        \caption{Squat}
    \end{subfigure}
    \caption{Motions from the imitation benchmark~\cite{retargetting}, with pink payload placed on the arms.}
    \label{fig:motions}
\end{figure}

\section{Experimental setup}

Three balancing motions from the imitation benchmark of~\cite{retargetting} are selected - squat, kung fu and pistol squat (Fig.~\ref{fig:motions}) - and a single policy is trained on all three simultaneously.
The clips are retargeted from human video onto the H1-2 kinematics by the direct dynamic retargeting procedure of~\cite{retargetting}, and are provided as reference trajectories of joint positions and velocities, root pose and body poses.

Isaac Lab~\cite{isaaclab} is used with 4096 parallel environments and the PPO implementation of~\cite{skrl}.
Each training episode lasts 20\,\text{s} and the policy runs at 30\,\text{Hz}.
The history encoder observes the 50 most recent observation-action pairs (1.67\,\text{s}); the short history fed directly to the policy body spans the 5 most recent pairs.
Episodes terminate on tracking deviation - if any end effector or the root deviates more than 0.5\,\text{m} from the reference~\cite{phc} - or on base contact, defined as a contact force above 1\,\text{N} on a non-foot link.
Motions are sampled at random, and several motions may be chained within a single episode.

\subsection{Observations, actions and rewards}

The observation $o_t$ consists of joint positions relative to the default configuration, joint velocities, projected gravity and base angular velocity, all obtained from proprioception; and base height and base linear velocity, obtained from an external motion-capture system.

The tracking goal $g_t$ is taken from frame $t+1$ of the reference motion and consists of the reference joint positions and velocities, root height, orientation, linear and angular velocity, and the positions of the key bodies (hands and feet) in the robot's local frame.

The action $a_t$ consists of target joint positions, tracked by the low-level PD controller.

At each timestep, the agent receives a reward $r_t$ consisting of tracking, regularization and constraint terms~\cite{retargetting, cat}, summarized in Table~\ref{tab:rewards} in the appendix.

\subsection{Domain randomizations}

As our main target of study, different payloads attached to the robot's arms are considered. We additionally include a standard set of domain randomizations and noise required for sim-to-real transfer~\cite{retargetting, omnixtreme}, summarized in Table~\ref{tab:domain_randomization}.

\begin{table}[h]
\centering
\caption{Domain randomization}
\label{tab:domain_randomization}
\small
\begin{tabular}{ll}
\toprule
\textbf{Parameter} & \textbf{Range / value} \\
\midrule
\multicolumn{2}{l}{\textit{Domain randomization}} \\
\midrule
Hand payload (per hand)                  & $[0.0,\ 6.0]\,\mathrm{kg}$ \\
Static friction                          & $[0.3,\ 1.5]$ \\
Dynamic friction                         & $[0.3,\ 1.5]$ \\
Torso CoM offset (x/y/z)                 & $[-0.05,\ 0.05]\,\mathrm{m}$ \\
Torso added mass                         & $[-2.5,\ 2.5]\,\mathrm{kg}$ \\
Joint stiffness                          & $\times[0.8,\ 1.2]$ (log-uniform) \\
Joint damping                            & $\times[0.8,\ 1.2]$ (log-uniform) \\
Joint calibration offset \cite{omnixtreme}                 & $[-0.01,\ 0.01]\,\mathrm{rad}$ \\
Actuator command delay & $\{0,1,2\}$ physics steps \\
\hspace*{0.5em}(per joint) & \hspace*{0.5em}($0$-$8.3\,\mathrm{ms}$) \\
\midrule
\multicolumn{2}{l}{\textit{Observation noise} (additive uniform, per control step)} \\
\midrule
Joint position                           & $\pm 0.005\,\mathrm{rad}$ \\
Joint velocity                           & $\pm 0.5\,\mathrm{rad/s}$ \\
Base height                              & $\pm 0.002\,\mathrm{m}$ \\
Projected gravity                        & $\pm 0.025$ \\
Base linear velocity                     & $\pm 0.1\,\mathrm{m/s}$ \\
Base angular velocity                    & $\pm 0.05\,\mathrm{rad/s}$ \\
\midrule
\multicolumn{2}{l}{\textit{Events}} \\
\midrule
Push velocity (every $6$-$10\,\mathrm{s}$) & $[-0.5,\ 0.5]\,\mathrm{m/s}$ (x, y) \\
\bottomrule
\end{tabular}
\end{table}
\setcounter{topnumber}{2}

% Declare this wide float early so LaTeX can place it at the top of page 5.
\begin{table*}[!t]
\vspace{0.5em}
\centering
\small
\setlength{\tabcolsep}{4pt}
\caption{Domain randomization evaluation summary (mean over 3 seeds) across all randomized parameters as in Table~\ref{tab:domain_randomization}. Evaluated on a 20\,\text{s} episode (the same as the training setup), where a single motion is repeated until early termination or timeout.}
\label{tab:sim_results}
\begin{tabular}{l c c c c}
\toprule
Motion & \textbf{Ours} & LSH & A-RMA & SH \\
\midrule
Kung fu & \textbf{562.98 $\pm$ 10.56} & 492.76 $\pm$ 12.25 & 514.63 $\pm$ 2.17 & 470.74 $\pm$ 9.78 \\
Pistol squat & \textbf{518.59 $\pm$ 14.21} & 423.49 $\pm$ 8.36 & 425.02 $\pm$ 2.92 & 404.61 $\pm$ 28.41 \\
Squat & \textbf{579.43 $\pm$ 12.76} & 479.51 $\pm$ 27.94 & 522.42 $\pm$ 2.23 & 500.64 $\pm$ 11.01 \\
\midrule
Norm. mean & \textbf{1.00 $\pm$ 0.02} & 0.84 $\pm$ 0.03 & 0.88 $\pm$ ${<}0.01$ & 0.83 $\pm$ 0.03 \\
\bottomrule
\end{tabular}
\end{table*}

\subsection{Baselines}

Our method was compared to two history-based approaches, Long and Short History (LSH)~\cite{lsh_cnn} and A-RMA~\cite{arma}, and an ablation variant with only a short history (SH)~\cite{bfm0, sonic, hub}.
As privileged information, A-RMA receives all randomized values (the domain randomization block of Table~\ref{tab:domain_randomization}).

\subsection{Architecture}

For all modules with a long history we use a 1D CNN with the following convolutional parameters, following~\cite{lsh_cnn}: channels $[32,16]$, kernel sizes $[6,4]$, strides $[3,2]$.
For LSH this output is fed directly to the policy network.
For our method and A-RMA we additionally include a trunk MLP of size $[1024,512,256]$.
LSH is reported with its original shallow encoder, which we verified outperforms the deeper variant (Section~\ref{sec:lsh_ablation}); the deeper trunk is used only where it helps.
For the A-RMA privileged encoder we use size $[512,256,128]$.

For the policy body we use a mixture-of-experts model~\cite{phc} with 8 experts of size $[512, 256, 128]$.
The gate receives the same input as the experts: the short history, the tracking goal and, where applicable, the long-history latent.
Relative performance between methods followed the same trends with a plain MLP body; the MoE improved absolute performance for all methods and we therefore use it throughout.

The flow field is an MLP with hidden sizes $[512, 512, 512, 512]$.

\section{Results}

\subsection{Training}

\begin{figure}[h]
\centering
\includegraphics[width=\linewidth]{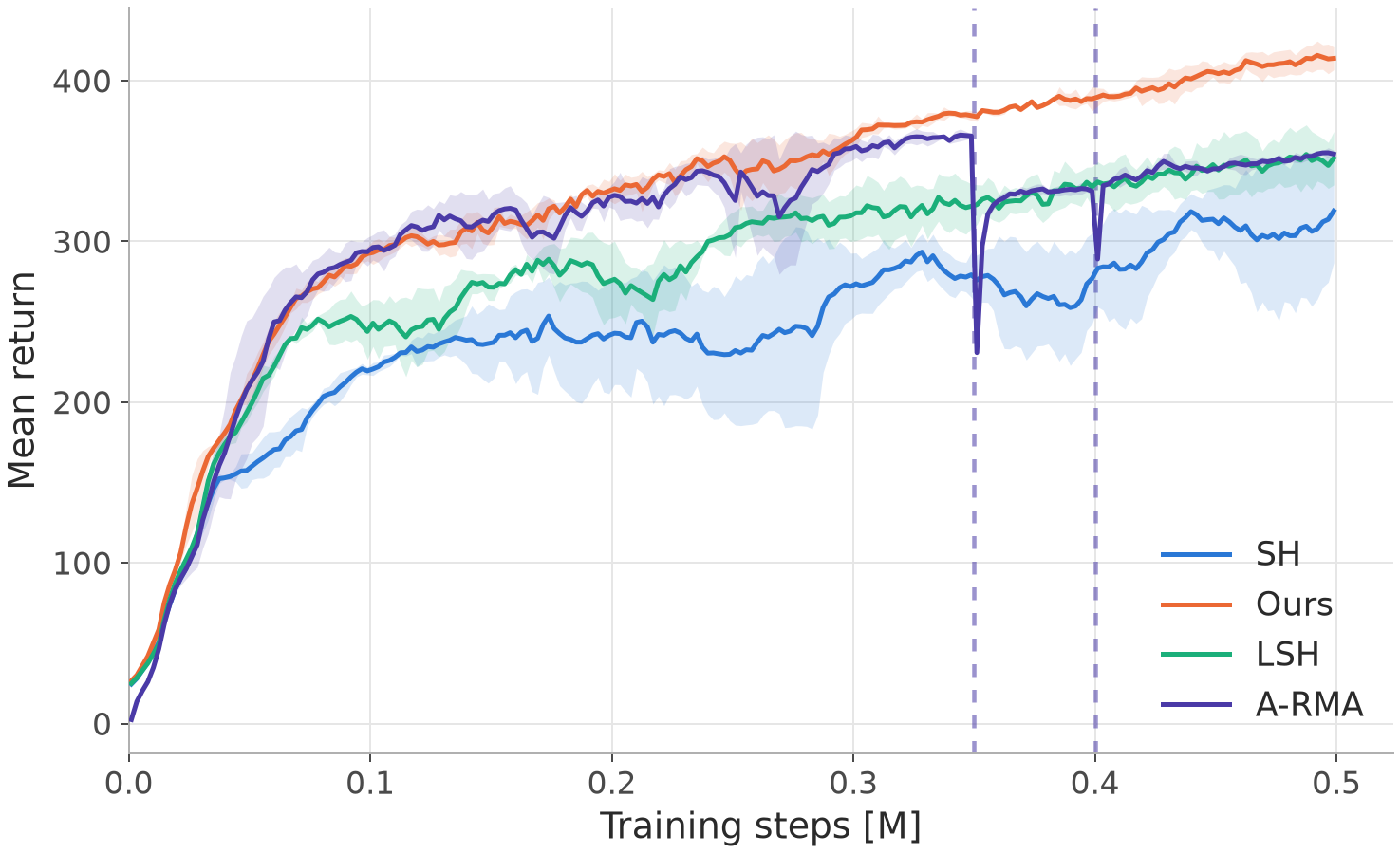}
\caption{Training curves with shaded areas indicating standard deviation across 3 seeds. Dashed lines indicate transitions between phases of the A-RMA training.
The training budget was fixed at 500k steps. Although all methods still improve at that point, the gains are slow, so training was terminated early.}
\label{fig:training}
\end{figure}

All methods are trained for 500k steps in total; the A-RMA baseline's budget is split into 350k (phase 1), 50k (phase 2) and 100k (phase 3).
Training curves are shown in Fig.~\ref{fig:training}, where our method achieves the highest final training return, with low variance across seeds.

The auxiliary objective adds computation. Mean wall-clock time on an H100 GPU was 37.91\,\text{h} for our method, 37.61\,\text{h} for A-RMA, 35.58\,\text{h} for LSH and 32.60\,\text{h} for SH, a modest overhead given the performance gains.

For all subsequent evaluations, for each run, the best of the checkpoints saved every 10k steps is selected according to mean training return. The same procedure is applied to every method.

\subsection{Simulation results}

All methods are first evaluated in Isaac Lab under the full domain randomization of Table~\ref{tab:domain_randomization}, with a single motion repeated within the 20\,\text{s} episode until early termination or timeout.
Results are given in Table~\ref{tab:sim_results}.
Our method achieves the highest return on all three motions, improving normalized mean return by 14\% over A-RMA, the strongest baseline.

\subsection{Hardware results}

We conduct hardware tests on the Unitree H1-2 robot, evaluating 3 seeds per method, each run twice.
Payload, when used, is placed on the robot's arms as in Fig.~\ref{fig:motions}.
In all cases we reconstruct the reward used during training, apart from the foot slip penalty, which is hard to estimate on hardware.
We also separately show the tracking error of the hands and feet, as an indication of how well the reference motion was captured.
Reported values are the mean and standard deviation across all seeds.
If instability occurred during a test, the test was stopped; values recorded before the instability are still included in the metrics, and failures are noted in the test description.
During the tests the robot is first started with a separately trained standing policy, which maintains stability in the default configuration, and then transitions to one repetition of the tested motion.
The same policy is always used across the three motions.

We also simulate the same scenarios for comparison of the simulation and hardware performance.

\subsubsection{Kung fu}

First, to assess adaptation performance, the kung fu motion is considered.
It has a clear phase of balancing on the left leg, which allows us to verify balancing ability with payload.
We first run tests without payload, then we place 4\,\text{kg} on the right arm of the robot.
In Table~\ref{tab:hardware_sim_results} we report return and tracking performance, as well as the time spent balancing on one leg.

\begin{table*}[t]
\vspace{0.5em}
\centering
\small
\setlength{\tabcolsep}{3.5pt}
\caption{Hardware vs.\ simulation across all three motions. Non-payload domain randomization from Table~\ref{tab:domain_randomization} is enabled in simulation except random pushes, which are disabled; hand payloads are fixed at the stated values. 4096 episodes per condition per policy seed in simulation. Kung fu is evaluated at 0 and 4\,kg right-arm payload (left arm unweighted), squat at 2\,kg per arm, and pistol squat unweighted. The reference single-leg hold time for kung fu is $\approx 2.37$\,s. Each simulation seed is first averaged over episodes; values are mean $\pm$ std across 3 seeds.}
\label{tab:hardware_sim_results}
\begin{tabular}{ll cccc cccc}
\toprule
 & & \multicolumn{4}{c}{Hardware} & \multicolumn{4}{c}{Simulation} \\
\cmidrule(lr){3-6}\cmidrule(lr){7-10}
Motion & Policy & Return & Hand [cm] & Feet [cm] & Hold [s] & Return & Hand [cm] & Feet [cm] & Hold [s] \\
\midrule
\multirow{4}{*}{\shortstack[l]{Kung fu\\(0\,kg)}} & \textbf{Ours} & {\boldmath$215.4\pm8.5$} & {\boldmath$8.1\pm1.3$} & {\boldmath$7.0\pm1.5$} & $2.11\pm0.13$ & {\boldmath$208.1\pm1.8$} & {\boldmath$9.9\pm0.3$} & {\boldmath$8.0\pm0.2$} & {\boldmath$1.99\pm0.15$} \\
 & A-RMA & $206.6\pm18.4$ & $8.4\pm1.4$ & $7.8\pm1.1$ & {\boldmath$2.17\pm0.04$} & $207.6\pm0.6$ & $10.3\pm0.2$ & $8.4\pm0.4$ & $1.95\pm0.18$ \\
 & LSH & $194.2\pm2.2$ & $21.4\pm1.3$ & $10.4\pm0.9$ & $1.93\pm0.24$ & $180.4\pm1.9$ & $26.0\pm1.6$ & $9.1\pm0.8$ & $1.83\pm0.11$ \\
 & SH & $205.0\pm10.6$ & {\boldmath$8.1\pm0.8$} & $9.2\pm2.3$ & $1.22\pm0.76$ & $195.5\pm6.7$ & $11.5\pm0.4$ & $10.0\pm0.0$ & $1.40\pm0.58$ \\
\midrule
\multirow{4}{*}{\shortstack[l]{Kung fu\\(4\,kg)}} & \textbf{Ours} & {\boldmath$209.3\pm9.7$} & $8.3\pm0.7$ & {\boldmath$8.3\pm1.9$} & {\boldmath$1.52\pm0.42$} & {\boldmath$201.8\pm3.5$} & {\boldmath$11.5\pm0.8$} & {\boldmath$9.1\pm0.4$} & {\boldmath$1.84\pm0.15$} \\
 & A-RMA & $192.0\pm22.9$ & $8.4\pm0.9$ & $8.8\pm1.4$ & $1.13\pm0.20$ & $199.1\pm2.4$ & $12.3\pm0.7$ & $10.2\pm0.9$ & $1.82\pm0.13$ \\
 & LSH & $190.3\pm5.9$ & $19.1\pm0.4$ & $10.2\pm0.3$ & $1.36\pm0.34$ & $181.1\pm2.3$ & $24.3\pm1.8$ & $9.5\pm0.6$ & $1.77\pm0.12$ \\
 & SH & $199.6\pm6.9$ & {\boldmath$7.5\pm1.8$} & $10.1\pm1.6$ & $0.91\pm0.47$ & $190.7\pm7.4$ & $12.6\pm0.3$ & $10.4\pm0.2$ & $1.29\pm0.51$ \\
\midrule
\multirow{4}{*}{\shortstack[l]{Squat\\(2\,kg\\per arm)}} & \textbf{Ours} & $190.6\pm9.4$ & $11.8\pm1.4$ & $12.1\pm1.2$ & -- & {\boldmath$195.8\pm1.0$} & {\boldmath$9.9\pm0.7$} & {\boldmath$5.7\pm0.3$} & -- \\
 & A-RMA & {\boldmath$203.6\pm2.2$} & {\boldmath$8.8\pm1.0$} & {\boldmath$8.0\pm0.4$} & -- & $194.5\pm0.9$ & $10.3\pm0.3$ & $5.9\pm0.2$ & -- \\
 & LSH & $185.6\pm2.9$ & $20.3\pm1.4$ & $12.5\pm0.6$ & -- & $172.0\pm2.7$ & $27.8\pm1.5$ & $5.8\pm0.6$ & -- \\
 & SH & $172.4\pm37.8$ & $12.2\pm2.7$ & $13.8\pm3.8$ & -- & $189.3\pm1.0$ & $12.6\pm0.5$ & $5.9\pm0.2$ & -- \\
\midrule
\multirow{4}{*}{\shortstack[l]{Pistol\\squat\\(0\,kg)}} & \textbf{Ours} & $154.5\pm18.7$ & $9.7\pm1.4$ & {\boldmath$9.1\pm1.6$} & -- & {\boldmath$182.8\pm0.8$} & {\boldmath$10.5\pm0.2$} & {\boldmath$8.8\pm0.6$} & -- \\
 & A-RMA & $128.3\pm22.3$ & {\boldmath$7.7\pm0.7$} & $10.9\pm1.5$ & -- & $178.1\pm3.2$ & $11.7\pm0.3$ & $9.4\pm1.1$ & -- \\
 & LSH & {\boldmath$173.1\pm1.2$} & $19.9\pm2.8$ & $10.7\pm1.6$ & -- & $160.8\pm2.5$ & $26.5\pm3.4$ & $9.4\pm0.5$ & -- \\
 & SH & $103.3\pm4.6$ & $9.8\pm2.3$ & $11.8\pm2.5$ & -- & $169.7\pm3.8$ & $13.7\pm2.0$ & $11.2\pm0.9$ & -- \\
\bottomrule
\end{tabular}
\end{table*}

Instability that required early termination occurred twice with A-RMA during these tests: once without payload and once with.

\subsubsection{Squat and pistol squat}

To better understand multi-motion capabilities we study the remaining two motions trained for each policy: squat and pistol squat.
In the case of the pistol squat we evaluate only without payload, as it is a harder movement that is already challenging for the robot, and increasing the difficulty with a payload risks damaging it.
In the case of the squat, which is a more stable motion, we include only the harder case with 2\,\text{kg} payloads placed on both arms.
Results are presented in Table~\ref{tab:hardware_sim_results}.

During the pistol squat tests A-RMA and SH were not able to complete any trial; our method successfully completed 3 of 6 trials; LSH completed all trials.
During the squat tests instability occurred once for SH and once for our method.

\subsubsection{Summary of hardware results}

On hardware our method achieved the best return on the kung fu motion, achieving close tracking, and was second on both squat and pistol squat. LSH performed best on pistol squat thanks to its ability to maintain stability, but its tracking was substantially worse; A-RMA performed best on squat.

\begin{figure}[t]
\centering
\includegraphics[width=\linewidth]{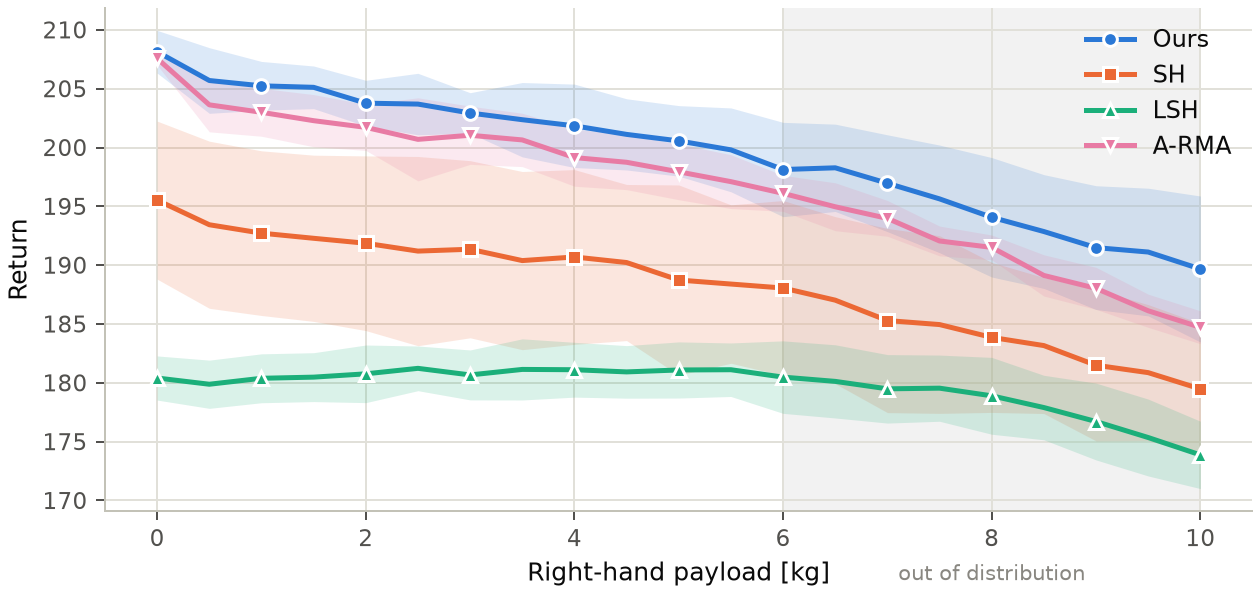}
\caption{Kung fu return in simulation versus right-hand payload under the evaluation conditions of Table~\ref{tab:hardware_sim_results}. Lines show means across three policy seeds; colored bands indicate $\pm1$ standard deviation. The gray region marks payloads beyond the training range ($>6$\,kg).}
\label{fig:payload_methods_return}
\end{figure}

Under the 4\,\text{kg} right-arm payload, our method achieves both the highest mean return and the longest mean single-leg hold time for kung fu in simulation and on hardware (Table~\ref{tab:hardware_sim_results}).
To place these hardware results in a broader payload context, Fig.~\ref{fig:payload_methods_return} provides a finer-grained simulation evaluation under the same conditions as the simulation results in Table~\ref{tab:hardware_sim_results}, varying the right-hand payload from 0 to 10\,\text{kg}.
Our method achieves the highest mean return at every tested payload, including payloads above the training limit of 6\,\text{kg}.

Our method optimizes tracking well, producing motion close to the reference, but the resulting more dynamic behavior appears to transfer less reliably to hardware.
These improvements in simulation under the given reward do not consistently translate into better hardware performance.
This suggests that our problem formulation in simulation is an incomplete proxy for hardware performance.
The resulting sim-to-real gap could be reduced either by bringing the simulation closer to the real system or by tuning the reward to discourage exploitation of simulator artifacts.

Although LSH achieves lower returns in simulation, it completes every tested motion on hardware without instability.
Its larger hand-tracking errors suggest a trade-off between tracking accuracy and stability, particularly on pistol squat, where it completes all six trials.
Although this behavior was consistent across the tested seeds, the algorithm contains no mechanism that explicitly encourages it, and it is suboptimal behavior under the training formulation.

Overall, SH performed worst, showing the importance of the long history encoder.
Its kung fu return was higher than LSH's, but only because LSH tracks hand motion poorly; SH's single-leg balancing was the worst of all methods.
A-RMA performed best on squat but could not complete the pistol squat at all, and fell twice during kung fu tests.
This can be interpreted as a need for more information than just parameter values from the history encoder.

\subsection{Ablations}

\subsubsection{Encoder architecture and training ablations} \label{sec:lsh_ablation}

Extending LSH's CNN with the MLP used in our method and A-RMA reduces performance when the encoder is trained with PPO alone, whereas the prediction objective enables effective use of the additional capacity (Table~\ref{tab:ablation-results}).
Combining prediction-based training with the PPO actor loss also results in a lower mean return than prediction-based training alone, supporting the choice of objective for the actor's encoder.

Sharing a single prediction-trained encoder between actor and critic results in a lower mean return than using separate encoders.
This supports training the actor's encoder with the prediction objective while allowing the critic's encoder to learn directly from the value loss.
One possible explanation is the asymmetry of the learning objectives: the critic solves a comparatively simpler regression problem, whereas the actor's encoder benefits from a dense prediction objective rather than the noisier policy-gradient signal.

\subsubsection{Payload training ablation}

To isolate the impact of payload adaptation training, we also run an ablation study, training our method without payload randomization and evaluating it with payload (Table~\ref{tab:ablation-results}).

\begin{table}[h]
\centering
\small
\setlength{\tabcolsep}{4pt}
\caption{Ablation study results (mean over 3 seeds).
Combined motions: motion chaining within a single episode.}
\label{tab:ablation-results}
\begin{tabular}{l c}
\toprule
Method & Combined motions \\
\midrule
\textbf{Ours} &
{\boldmath$550.37\pm12.07$} \\

Ours + PPO actor loss & $541.24\pm35.66$ \\
Ours + shared encoder & $509.96\pm15.46$ \\

Ours w/o payload training &
$418.29\pm34.65$ \\

\midrule

LSH &
$473.93\pm14.13$ \\

LSH capacity-matched encoder  &
$360.65\pm59.71$ \\
\bottomrule
\end{tabular}
\end{table}

\subsection{Latent space analysis}
To examine how payloads and motions are represented, we project the latents collected during simulation runs to two dimensions with t-SNE.

\begin{figure}[h]
\vspace{0.5em}
\centering
\includegraphics[width=\linewidth]{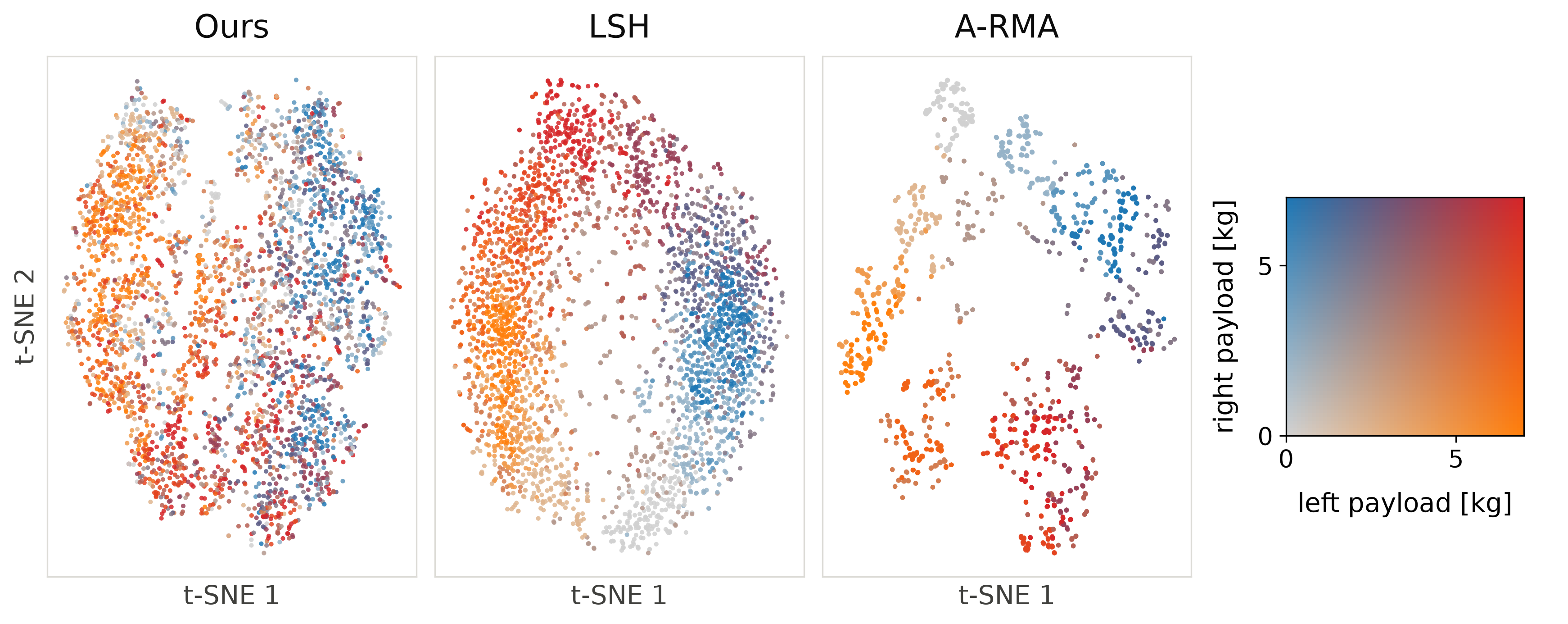}
\caption{t-SNE projection of latents for different payloads, for the kung fu motion at 2.3\,\text{s} - the moment of balancing on one leg.}
\label{fig:latent_payloads}
\end{figure}

Fig.~\ref{fig:latent_payloads} confirms that payload information is recoverable from the latent for every history-based method: all three show organization by payload mass at the single-leg phase.
The methods therefore differ not in whether the payload is encoded, but in what else the latent represents.

\begin{figure}[h]
\centering
\includegraphics[width=\linewidth]{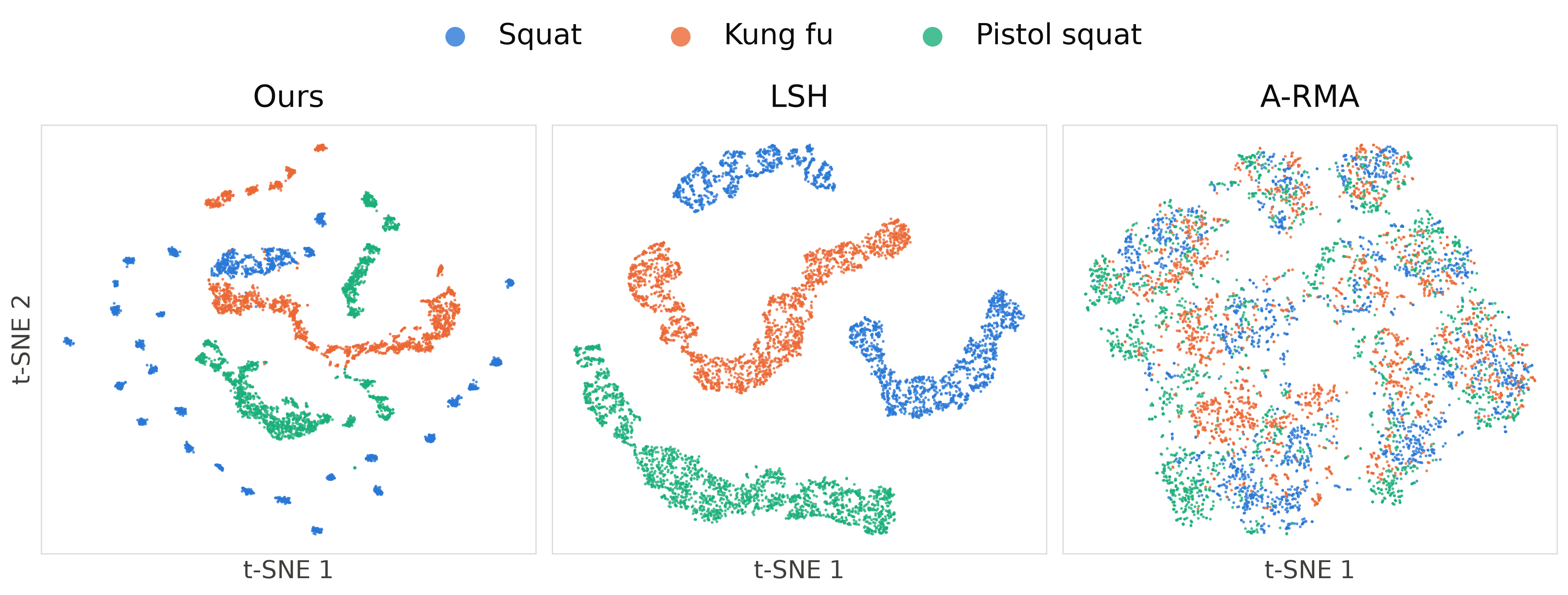}
\caption{Latent representations along trajectories, projected to 2D with t-SNE and colored by motion.}
\label{fig:latent_motions}
\end{figure}

As shown in Fig.~\ref{fig:latent_motions}, both our method and LSH show organization by motion, while A-RMA's motion representations are more mixed.
This is consistent with A-RMA's second training phase, which trains the history encoder to regress the privileged parameter vector: that vector contains the randomized dynamics parameters but carries no information about which motion is being executed.

\subsection{Summary}

The two baselines differ from our method along two distinct axes.

The first is what the latent represents. As shown in Fig.~\ref{fig:latent_motions}, our method and LSH both organize the latent by motion, while A-RMA's latents are mixed across motions and organized mainly by the randomized values, such as the payload (Fig.~\ref{fig:latent_payloads}).

The second axis is how the encoder is trained, and this is what separates our method from LSH, since motion structure alone does not. The prediction objective lets us train a substantially deeper encoder, while the same architecture trained end-to-end by the RL objective alone degrades LSH's performance (Section~\ref{sec:lsh_ablation}).

\section{Discussion and Future Work}

We have shown that our proposed auxiliary future-observation prediction objective improves the training of a long-history encoder for multi-motion humanoid balancing.
The resulting policy achieves higher return than A-RMA and the PPO-only LSH baseline across three dynamic balancing motions in simulation, and achieves both the highest mean return and the longest mean single-leg hold time under an unobserved 4\,\text{kg} payload on hardware.

Our results demonstrate that the auxiliary prediction objective enables effective training of a larger history encoder than the PPO-only LSH baseline.
Compared with A-RMA, our method uses simpler, single-phase online training and shows clearer organization of the latent representation by motion alongside payload information.
These findings support learning history representations that capture both motion and environment conditions.
Future work will evaluate whether the benefits of training a larger history encoder for multiple motions extend to the broader motion repertoires of general-purpose humanoid controllers~\cite{sonic,bfm0}.

\section*{Acknowledgements}

This research was supported by ANITI IA Cluster project 23-IACL-0002 and ANR-19-PI3A-0004.
This work was granted access to the HPC resources of IDRIS under the allocations 2026-A0191016928, 2026-AD011016368R1, 2026-AD011016104R1 made by GENCI.

\bibliographystyle{IEEEtran}
\bibliography{biblio}

\appendix

\subsection{Reward structure}

\begin{table}[h]
  \centering
  \caption{Reward terms and constraints. Imitation terms use an exponential kernel
  $r=\exp(-\lVert e\rVert^2/\sigma^2)$ where $\lVert e\rVert^2$ is the \emph{sum} of squared
  errors over the scored quantities.}
  \label{tab:rewards}
  \footnotesize
  \setlength{\tabcolsep}{3pt}
  \begin{tabular}{ll}
    \toprule
    \textbf{Term (quantity / condition)} & \textbf{Expression} \\
    \midrule

    \multicolumn{2}{l}{\emph{Imitation (tracking) rewards}}\\

    Joint position $q$ &
    $0.5\,\exp(-\sum(q-q^{*})^2/4.0)$ \\

    Joint velocity $\dot q$ &
    $0.1\,\exp(-\sum(\dot q-\dot q^{*})^2/100.0)$ \\

    \makecell[l]{Pelvis position\\\hspace*{0.5em}and orientation} &
    $0.15\,\exp(-(\lVert e_p\rVert^2+0.1\,\theta^2)/0.2025)$ \\

    \makecell[l]{Pelvis linear\\\hspace*{0.5em}and angular velocity} &
    $0.1\,\exp(-(\lVert e_v\rVert^2+0.1\lVert e_\omega\rVert^2)/1.0)$ \\

    \makecell[l]{End-effector position\\\hspace*{0.5em}(hands and feet)} &
    $0.15\,\exp(-\sum_i\lVert e_{\mathrm{ee},i}\rVert^2/0.1024)$ \\

    Foot height &
    $0.3\,\exp(-\sum_f(z_f-z_f^{*})^2/0.0225)$ \\

    \addlinespace
    \multicolumn{2}{l}{\emph{Regularization (penalty) terms}}\\

    Joint acceleration $\ddot q$ &
    $-1\times10^{-7}\sum \ddot q^2$ \\

    Joint torque $\tau$ &
    $-1\times10^{-7}\sum \tau^2$ \\

    Action rate &
    $-0.1\sum(a_t-a_{t-1})^2$ \\

    Joint velocity $\dot q$ &
    $-5\times10^{-3}\sum \dot q^2$ \\

    \makecell[l]{Foot slip\\\hspace*{0.5em}(planar foot speed\\\hspace*{0.5em}in contact)} &
    $-0.2\sum_f \mathds{1}[\mathrm{contact}]\,\lVert v_{f,xy}\rVert$ \\

    \makecell[l]{Self-collision proximity\\\hspace*{0.5em}(hand-hip)} &
    $-10.0\sum_j\max(0.14-d_j,0)^2$ \\

    \makecell[l]{Self-collision proximity\\\hspace*{0.5em}(ankle-ankle)} &
    $-10.0\sum_j\max(0.13-d_j,0)^2$ \\

    Pelvis min.\ height &
    $-20.0\,\max(0.72-z,0)^2$ \\

    \addlinespace
    \multicolumn{2}{l}{\emph{CaT constraints~\cite{cat}}}\\

    Joint position limits & $p_{\max}=0.25$ \\
    Joint velocity limits & $p_{\max}=0.25$ \\
    Joint torque limits & $p_{\max}=0.25$ \\

    \bottomrule
  \end{tabular}
\end{table}

\subsection{Hyperparameters}

\begin{table}[!ht]
\centering
\caption{Training hyperparameters.}
\label{tab:hyperparams}
\footnotesize
\setlength{\tabcolsep}{3pt}
\begin{tabularx}{\columnwidth}{@{}Xl@{}}
\toprule
\textbf{Parameter} & \textbf{Value} \\
\midrule

\multicolumn{2}{@{}l}{\textit{PPO}} \\
Rollout length & 24 \\
Learning epochs / mini-batches & 5 / 8 \\
Discount $\gamma$ / GAE $\lambda$ & 0.99 / 0.95 \\
Learning rate & $2\times10^{-5}$, KL-adaptive (target 0.01) \\
Clip ratio / value clip & 0.2 / 0.2 \\
Entropy coefficient & 0.01 \\
Gradient norm clip & 50.0 \\
Observation normalization & Running standard scaler (clip 5.0) \\

\midrule

\multicolumn{2}{@{}l}{\textit{Auxiliary prediction objective}} \\
Prediction period $K$ & 5 PPO updates \\
Prediction steps $M$ & 20 \\
Batch size & 2048 \\
Replay capacity & 1000 slots $\times$ 4096 envs \\
Learning rate ($\phi^H$, $\psi$) & $3\times10^{-4}$ (Adam) \\
KL weight $\lambda$ & 0.01 \\
Target update rate $\alpha$ & 0.001 (lowered from 0.005 in \cite{infom}) \\
Euler steps for $\bar{o}_f$ & 10 \\
Latent dimension & 256 \\

\bottomrule
\end{tabularx}
\end{table}

\end{document}